\pdfoutput=1
\documentclass{article}
\usepackage{iclr2027_conference,times}
\iclrfinalcopy
\usepackage[utf8]{inputenc}
\usepackage[T1]{fontenc}
\usepackage{graphicx}
\usepackage{booktabs}
\usepackage{amsmath,amssymb}
\usepackage{xcolor}
\usepackage{colortbl}
\usepackage{microtype}
\usepackage{hyperref}
\definecolor{citeblue}{HTML}{1D4ED8}
\hypersetup{colorlinks=true, citecolor=citeblue, linkcolor=black, urlcolor=citeblue}
\usepackage{url}
\graphicspath{{figures/}}

\newcommand{\Cin}{\mathrm{C}}
\definecolor{ccanine}{HTML}{155dfc}
\definecolor{cfeline}{HTML}{ff6900}

\title{On the Geometry of Hierarchy: An Empirical\\Study in Vision and Language Transformers}

\author{
  Arnau Marin-Llobet$^{1}$ \quad Thomas Fel$^{2}$ \quad Michael~J. Tarr$^{3,\dagger}$ \quad Demba~E. Ba$^{1,4,\dagger}$ \\
  $^{1}$Harvard University \quad $^{2}$Goodfire AI \quad $^{3}$Carnegie Mellon University \quad $^{4}$Kempner Institute
}

\begin{document}
\raggedbottom
\maketitle
\lhead{Preprint, accepted to ICLR 2027}
\begingroup
\renewcommand\thefootnote{}
\footnotetext{$^{\dagger}$Equal supervision.}
\footnotetext{Project page: \url{https://arnaumarin.github.io/hierarchy/}}
\endgroup

\vspace{-0.7cm}
\begin{abstract}
Does hierarchy in the data become hierarchy in the representation, and if so, in what geometric form? The taxonomies that label vision and language datasets are often hierarchical, but a network trained on them is never told that a beagle is a dog, an animal, or a living thing; so whether a model's representations carry the taxonomic tree, and in what shape, must be tested empirically. We define two measurements: whether a child concept's subspace is contained in its parent's, and whether the parent's feature fires concurrently with the child's. In small transformers trained on synthetic data, tree-structured training data gives rise to nested subspaces, whereas data without hierarchical structure does not. Similarly, across all families of pretrained large vision, language, and vision-language models (VLMs) we tested -- examining the image encoders of the latter -- hierarchical nesting is present, aligns with the ground-truth semantic tree, and varies little with model size.
At the same time, the readouts across models differ depending on the training objective. VLMs (e.g., CLIP) preserve the parent firing on the child at the output, class-supervised models (e.g., ViT) preserve a portion of it, and self-supervised models such as DINOv2 preserve less of it. Our results indicate that semantic hierarchies in the training data are naturally encoded in nested model subspaces rather than in single directions; however, how much of this hierarchy stays readable differs with the training objective.
\end{abstract}

\vspace{-0.5cm}
\section{Introduction and Related Work}
\label{sec:intro}
\label{sec:related}
\vspace{-0.25cm}

{From Porphyry's tree to WordNet, concepts have long been organized by inheritance: the tree associated with Porphyry's \emph{Isagoge} arranged species beneath genera through successive differences, and WordNet is its modern computational counterpart. In both, a beagle is a dog, a dog is a mammal, and mammals are living things.
Taxonomies for both vision and language datasets are constructed this way, yet networks trained on these datasets receive only leaf-level labels or no labels at all. Here we ask two questions: Do the learned representations reflect the dataset's underlying taxonomic structure? If so, what geometric form does that structure take?}

{We hypothesize that if a taxonomic hierarchy is represented within the network, inheritance should hold in the activations as it holds in the original tree. That is, knowledge about a parent concept should transfer to its subclasses, a probe for the parent should generalize to unseen children, and a feature for the parent should also fire on the child. Although routinely assumed, these properties are rarely measured, which matters for three reasons. \textit{Detection:} A self-supervised or class-supervised encoder is never told that a beagle is a dog, so whether the tree is present at all, where it is instantiated in the network, and whether the answer depends on the training target are open questions.
\textit{Method:} A direction gives a linear probe and a steering vector, and a subspace gives a projection, so the geometry that reads a concept is the one along which it can be steered or transferred to its subclasses. \textit{Existing tools}, such as probes and steering vectors \citep{park2024linear,turner2023activation}, concept erasure by projection \citep{ravfogel2020null,belrose2023leace}, hierarchy-aware networks \citep{bilal2018cnn} and hierarchical sparse autoencoders \citep{costa2025}, assume a particular geometry for hierarchy, and their effectiveness depends on how well that assumption holds in the network being analyzed.}

{The latter two reasons rest on what is already known about the geometry of representations. Interpretability has moved through successive pictures of what a representation is, from units \citep{bau2017dissection} and directions \citep{mikolov2013,park2024linear} to probes \mbox{\citep{alain2017,belinkov2022}}, to superposition \citep{elhage2022superposition} and sparse features \citep{bricken2023,templeton2024}, and to some features being irreducibly multi-dimensional \citep{engels2025}. The linear representation hypothesis underlying these methods is itself being sharpened, since a feature that is linearly represented need not be linearly accessible, and requiring linear access bounds how many features a layer can hold \citep{garg2026}. That is, each time something is learned about the geometry, a method follows.}

{Notably, several tools assume a geometry of hierarchy and build it in. For example, hyperbolic and entailment-cone embeddings place general concepts near the origin and specific ones inside their cones \citep{nickel2017,ganea2018,desai2023,pal2025}, while order and box embeddings nest the child's box inside the parent's \citep{vendrov2016,vilnis2018,li2019}. Matryoshka representations and Matryoshka and matching-pursuit sparse autoencoders put general information in the first coordinates or the first latents \citep{kusupati2022,bussmann2025,costa2025}. Hierarchy-aware losses shape the classifier directly \citep{bertinetto2020}. Finally, sparse autoencoders with an explicit concept hierarchy have been proposed for language models \citep{muchane2025}. Closest to our question, \citet{park2024} extend the linear representation hypothesis to hierarchical concepts. In the unembedding space of a language model, whitened so that the causal inner product is Euclidean, they show that the vector of a parent concept is orthogonal to the difference between a child's vector and the parent's, and that the children of a categorical concept form a simplex -- something they verify on WordNet concepts in both Gemma and LLaMA.
Their result concerns concept vectors, means, and their relative arrangement, whereas our nested subspace hypothesis concerns the spread of a concept and the directions along which a concept's members vary. The two are complementary: a child--parent mean offset can be orthogonal to the parent's mean vector while still lying within the parent's subspace of variation.

Recent work tests whether unsupervised dictionaries recover hierarchical structure, identifying feature absorption as an obstacle \citep{grandien2026}. We likewise examine hierarchical structure, but measure it directly in raw activation space rather than whitened unembedding coordinates, testing vision encoders, language models, and VLMs against matched nulls. Our central question is whether, and in what geometric form, hierarchical structure emerges in ordinarily trained networks.}

We study this empirically by treating each concept as a cloud of activations elicited by its members and its subspace as the small set of directions along which that cloud varies. We characterize hierarchy through a single geometric relation: the child's subspace is \emph{contained} within the parent's. We call this the \emph{nested subspace hypothesis:} {every way in which beagles vary is also a way in which dogs vary, while dogs may vary in additional ways} \citep{rosch1976}. {This relation has a behavioral counterpart: a parent feature \emph{activates} whenever a child feature does. We measure this activation pattern separately using probes or sparse features for the parent.}

We test both forms of hierarchy, first in toy transformers trained on data with a controlled hierarchy, then in several families of large vision encoders trained with self-supervision, class supervision, or language supervision, as well as several families of language models, using concepts organized by WordNet. We find that deep networks encode concept hierarchies as nested subspaces and that how much of the hierarchy remains readable at the output varies with the training objective. Our contributions are as follows.

\vspace{-0.25cm}
\begin{itemize}
\item \textbf{Controlled evidence that hierarchy in the data produces nested subspaces.} In toy transformers, every child's subspace nests within its parent's across supervision regimes, while training on data without hierarchy produces no nesting (Section~\ref{sec:toy} and Appendix~\ref{app:competing}).
\item \textbf{Evidence of nested concept subspaces across large pretrained networks.} Across all vision encoders, language models, and VLMs tested, nesting follows the semantic tree, strengthens or remains stable toward the output, and varies little with model size. It is present at every depth of the vision encoders, while in several language models it becomes more detectable in the later layers (Section~\ref{sec:large}).
\item \textbf{Evidence that the readout of the hierarchy varies with the training objective.} At the output, language-supervised vision models retain parent-feature activation for child concepts, class-supervised models retain it partially, and self-supervised encoders lose most of it, with greater losses in larger models. Language models trained solely on text also retain this activation pattern (Section~\ref{sec:large}).
\end{itemize}

\vspace{-0.25cm}
\section{Problem Formulation}
\label{sec:formulation}
\label{sec:models}
\vspace{-0.25cm}

All experiments share the same structure. Each network receives inputs whose concepts are organized by a tree, and we examine how a child concept's activations relate to its parent's. The toy, vision, and language settings share three ingredients: definitions of concept activations and subspaces, two measurements evaluated along parent--child edges, and a matched null for each measurement. Only the data and networks differ between sections.

{\textbf{Concepts and subspaces.} A \emph{concept} $x$ is represented by a set of activations $A_x \subset \mathbb{R}^D$, corresponding to its members at a given layer of a given network. We subtract the layer's global mean from all activations once and compute every measurement in raw activation space using the Euclidean inner product -- the geometry in which probes, steering vectors, and sparse autoencoders operate. Our measurements are therefore not directly comparable to those reported in whitened unembedding coordinates, as in \citet{park2024}. One running pair is used throughout; for example, $c=$ \emph{dog} and $p=$ \emph{mammal}. The subspace of a concept is the PCA basis $B_x \in \mathbb{R}^{D\times d_x}$ of $A_x$ centered at its own mean, holding $90\%$ of the within-concept variance and capped at $80$ dimensions. This subspace spans the directions along which the members of $x$ differ from one another, for example, the ways an input can change while remaining a \emph{dog}. However, it says nothing about where the concept sits. Other estimators of the subspace give the same results (Appendix~\ref{app:details}).}

{\textbf{Concept features.} The \emph{feature} of a concept $x$ is its difference-of-means detector. The feature direction is the concept mean $\mu_x$ after global centering, the difference between the mean of $x$ and the mean of everything, and its threshold sits halfway between the two means,
\begin{equation}
z_x(a) \;=\; \mathrm{ReLU}\!\big(\langle a, \mu_x/\lVert\mu_x\rVert\rangle - \tfrac{1}{2}\lVert\mu_x\rVert\big),
\end{equation}
and $x$ \emph{fires} on $a$ when $z_x(a) > 0$. This is the mass-mean probe of \citet{marks2023}, which generalizes better than a trained logistic probe \citep{marks2023,li2023}, and the direction along which activation steering moves a model \citep{rimsky2024}. It requires no training and need not match the detector learned by a trained probe or a sparse autoencoder.}

{\textbf{Two measurements.} Containment and subsumption are defined as:
\begin{equation}
\Cin(c \subset p) \;=\; \tfrac{1}{d_c}\,\lVert B_p^{\top} B_c \rVert_F^2 \;=\; \tfrac{1}{d_c}\textstyle\sum_i \cos^2\theta_i , \qquad S(p \mid c) \;=\; P\big(z_p > 0 \mid z_c > 0\big),
\label{eq:sigs}
\end{equation}
where $\theta_i$ are the principal angles between the two subspaces (the smallest rotations that bring each direction of the child's variation into the parent's span), and $B_p$ is always the held-out basis. For \emph{dog} (child) and \emph{mammal} (parent), $\Cin = 1$ exactly when the subspace of \emph{dog} lies inside that of \emph{mammal}, and $S(p\mid c)$ is how often \emph{mammal} fires when \emph{dog} does, over a background sample of the layer's activations. Held out, containment is a graded score that stays well below one even between two samples of the same concept, so we read it against matched nulls (Appendix~\ref{app:details}). Containment is the nested subspace hypothesis itself. Subsumption, what a probe or feature for the parent sees on the child, is a separate measurement and not a consequence of containment. Containment concerns the directions along which a concept varies, subsumption where the child's members sit along the parent's mean direction, and either can hold without the other. Both follow if the child's cloud lies inside the parent's, the picture we test, and tools use both (projections on subspaces, probes on directions). Since a subspace is the linear span of a cloud, span containment is necessary for cloud containment, and curvature inside the spans is a separate question (Appendix~\ref{app:manifold}). Base rates force the direction of the subsumption asymmetry, since $P(p|c)-P(c|p) = P(c \cap p)(f_p - f_c)/(f_c f_p) > 0$ whenever parents fire more often ($f$ is a firing rate), so its falsifiable content is that $P(\text{parent}\mid \text{child})$ nears its ceiling and collapses for a matched unrelated concept.}

To isolate each measurement from its specific confound, we evaluate it against a null baseline, following the control-task framework of \citet{hewitt2019}. Specifically, containment is compared to a random subspace matching the child's dimension; subsumption is compared to control concepts that are neither ancestors nor descendants of the child, matched to the parent's firing rate; and containment under a shuffled pairing of the same concepts (pairing the child with the held-out subspace of an unrelated parent) is subtracted to isolate the \emph{tree-specific} component. We consider an effect \emph{alive} in a network if its held-out value exceeds the matched null with non-overlapping $95\%$ cluster-bootstrap intervals across parent concepts. Appendix~\ref{app:details} provides the rationale for each null baseline, exact sample sizes, and a sensitivity sweep.

\begin{figure}[b]
\centering
\includegraphics[width=0.9\linewidth]{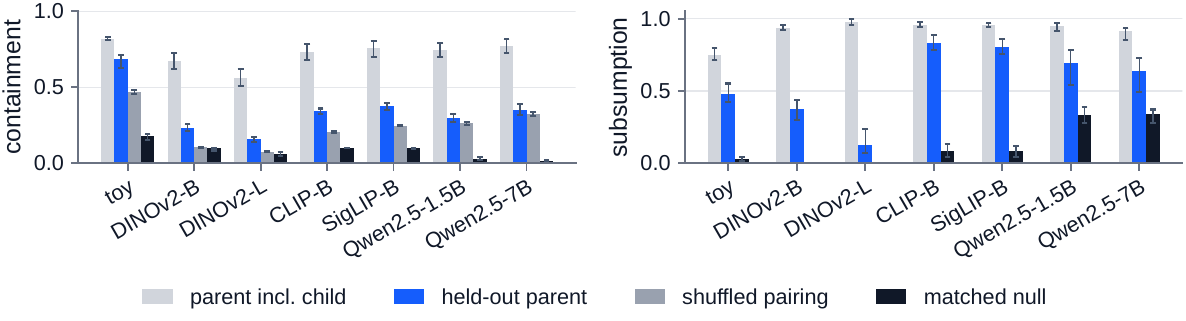}
\vspace{-0.25cm}
\caption{\textbf{Held-out parents contain their children.} Containment (left) and subsumption (right) with the parent estimated from all its members (light gray) or from its other children only (blue), in an unrelated parent's held-out subspace (mid gray, shuffled pairing) and under the matched null (dark).}
\vspace{-0.5cm}
\label{fig:controls}
\end{figure}

{\textbf{Held-out parents.} Because a parent's members include its child's, the parent's covariance has a range that contains the child's. A parent's subspace estimated from all of its members therefore contains the child's directions by construction, subject to basis truncation. To avoid this artifact, we always estimate the parent's subspace and feature using only members of the parent that do not belong to the child under evaluation. Containment thus tests whether a subspace estimated from siblings captures the held-out child's variation -- that is, whether the parent's span generalizes to a child excluded from its estimation. We report containment estimated from all parent members only once, to quantify the size of the artifact (Figure~\ref{fig:controls}), and exclude it from all other analyses.}

\vspace{-0.25cm}
\section{Toy Models}
\label{sec:toy}
\vspace{-0.25cm}

We start with toy transformers trained on data whose hierarchy we control, and ask whether a transformer trained on hierarchical data acquires nested subspaces, whether one trained without hierarchy does not, and how the nesting changes across layers.

\textbf{Setup.} Inputs are generated from an explicit tree, $X = ZW$, where $Z$ is the ancestor-closure indicator of a WordNet subtree and $W$ a random projection, so that the hierarchy is fully controlled. We train toy transformers (width $256$, $8$ to $40$ layers, with a width and depth sweep from $64$ to $512$ dimensions and $2$ to $40$ layers) on these inputs, a forty-layer model on the full tree and five eight-layer variants supervised with leaf labels only, parent labels, the four deepest concepts of each input, a noisy variant, and independent random labels as the no-hierarchy control.
 The same three families (\emph{dog}, \emph{fish}, \emph{building}) are used in every UMAP figure.

\begin{figure}[t]
\centering
\includegraphics[width=0.9\linewidth]{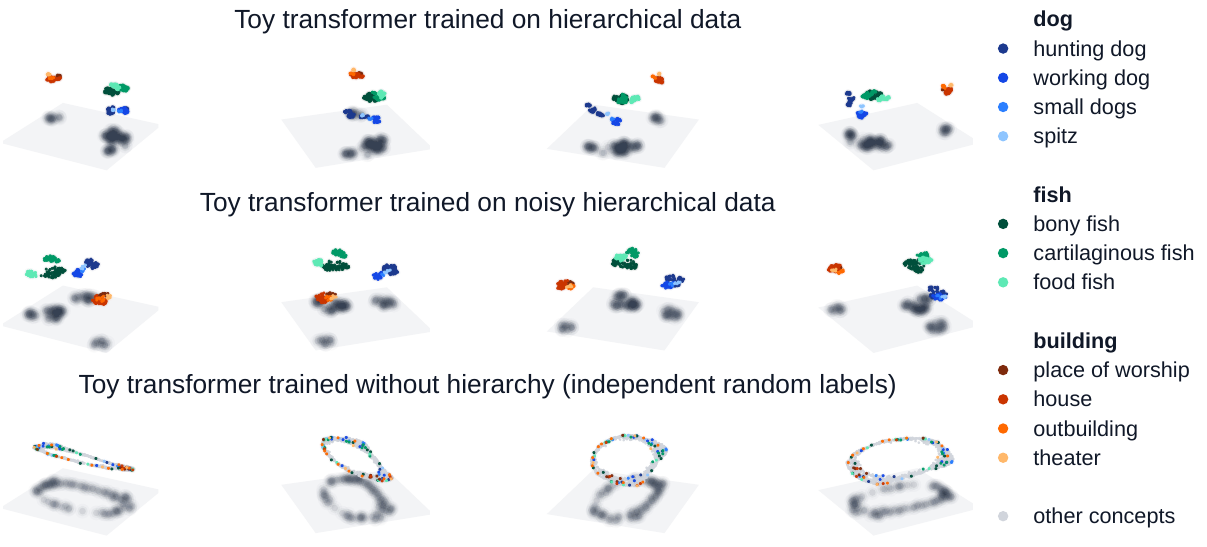}
\vspace{-0.25cm}
\caption{\textbf{Toy transformers with and without hierarchy.} Three-dimensional UMAP of the final-layer activations of inputs from the \emph{dog} (blues), \emph{fish} (greens) and \emph{building} (oranges) families. Each point is one input, colored by its child concept as a tint of the family hue. The top two toys were trained on hierarchical data, the bottom one on independent random labels (other concepts in gray). Each row rotates the same embedding.}
\vspace{-0.5cm}
\label{fig:toygallery}
\end{figure}

\textbf{Hierarchy in the data produces nested subspaces.} We measure held-out containment and subsumption on the toy transformers trained on synthetic conditions. Across all conditions, models trained on hierarchical data consistently nest child concepts within their parent's subspace, whereas the model trained on independent labels does not. In the embeddings (Figure~\ref{fig:toygallery}) the tree-trained toy models place each family in its own cluster and each child in its own region inside that cluster, whereas the random-label control is a structureless ring in which the same children are scattered among all other concepts. The numbers agree: held-out containment sits far above the dimension-matched null under every scheme with a tree in the data, including leaf labels only, where the model is never shown any ancestor, and the random-label control's containment is pure set inclusion with no tree-specific part (Appendix~\ref{app:toy}). Explicit ancestor supervision barely changes the geometry, and neither does capacity, since the width and depth sweep (not shown) leaves the nesting where it is. The tree in the data suffices.

\textbf{Tree-specific nesting grows with depth.} We follow both signatures at different depths of the forty-layer model trained on the full tree, each time against the shuffled pairing and the rate-matched null. The raw containment number hides the trend and the tree-specific part shows it. Raw held-out containment is nearly flat from first stored layer to output, but its value under a shuffled pairing falls with depth, so the part that belongs to the tree grows layer by layer and is largest at the output. The rate-matched null of subsumption falls from its ceiling at the first stored layer to about half in the middle of the network and collapses at the output, and the held-out value stays above it after the first layer, though it drops from near its ceiling to about half at the output.
 With both measurements behaving as expected under a controlled hierarchy, we now turn to networks trained on natural images and text.

\vspace{-0.25cm}
\section{Large Vision and Language Models}
\label{sec:large}
\label{sec:vision}
\label{sec:llm}
\label{sec:use}
\vspace{-0.25cm}

We apply the two measurements to large networks and ask how they behave across layers, training targets, and model size. The \emph{training target} of a network is the quantity its loss fits, a text embedding for the language-supervised encoders, a class label for the class-supervised ones, the network's own predictions for the self-supervised ones, and the next token for the language models. We first look at the geometry directly, then test both signatures at the output, and then vary one factor at a time.

\begin{figure}
\centering
\includegraphics[width=0.9\linewidth]{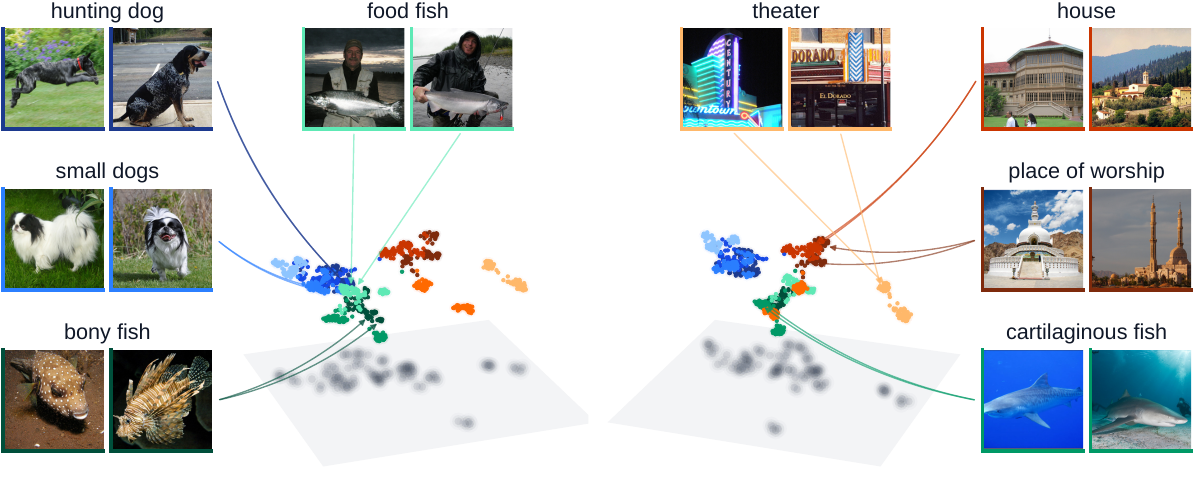}
\vspace{-0.25cm}
\caption{\textbf{In DINOv2, each family forms a cluster and each subfamily a region inside it.} Two rotations of one three-dimensional UMAP of the final-layer activations of images from the \emph{dog} (blues), \emph{fish} (greens) and \emph{building} (oranges) families. Each point is one image, colored by its child concept as a tint of the family hue. Around the panels, eight subfamilies with two example images each, framed in the subfamily's color, and an arrow from every image to the point it produced.}
\vspace{-0.45cm}
\label{fig:gallery}
\end{figure}

\textbf{Setup.} In vision, the $50{,}000$ ImageNet validation images \citep{deng2009} are organized by the WordNet hierarchy \citep{miller1995}. A concept is any WordNet node and its members are all images of classes below it (about $1{,}800$ concepts with at least $30$ images, and $1{,}370$ eligible parent-child edges). The vision encoders come in size ladders inside each training target. The self-supervised ladder is DINOv2 from small to giant \citep{oquab2023}. The class-supervised ladder is the AugReg ViTs trained with one recipe from tiny to large \citep{steiner2022}, together with ViT base and large \citep{dosovitskiy2021}. The language-supervised ladders are OpenCLIP trained on one dataset from B/32 to g/14 \citep{cherti2023}, OpenAI CLIP from B/32 to L/14 \citep{radford2021}, and SigLIP \citep{zhai2023} with its 2025 successor SigLIP~2 \citep{tschannen2025}. Twenty encoders in all, most at five layers. In language, for about $1{,}200$ WordNet concepts we take up to $30$ Wikipedia sentences in which one of the concept's words occurs, with the activation taken as the mean over the word's tokens. A parent's members are the sentences of its own words and of its descendants' words, and every parent is estimated without the child under test (Appendix~\ref{app:details}).
The language models are the Pythia suite from 70M to 6.9B, trained with one recipe \mbox{\citep{biderman2023}}, Qwen2.5 from 0.5B to 7B \citep{yang2024}, GPT-2 from small to XL \citep{radford2019}, Llama-3.1-8B \citep{grattafiori2024}, Gemma-2-2B \citep{gemma2024} and Gemma 3 from 1B to 12B \citep{gemma2025}. Additional details of the coverage of each analysis are listed in Appendix~\ref{app:coverage} (Table~\ref{tab:networks}).

\begin{figure}[t]
\centering
\includegraphics[width=0.9\linewidth]{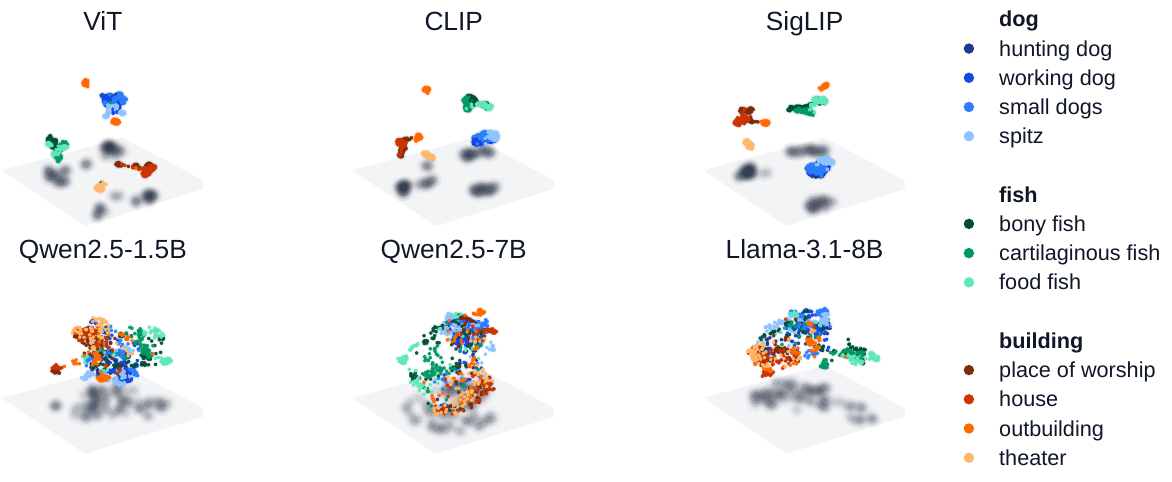}
\vspace{-0.25cm}
\caption{\textbf{The same three families in six more networks.} The activation embedding of Figure~\ref{fig:gallery} for three vision encoders (top) and three language models (bottom, one point per sentence occurrence of a concept word), one view each.}
\vspace{-0.25cm}
\label{fig:eight}
\end{figure}

\textbf{Clusters within clusters.} Before measuring anything we look at the activations directly. In every network a family of concepts forms a cluster, and inside it each child concept occupies its own region, so the picture is one of clusters within clusters. The nesting is sharpest in the vision encoders, and looser in the language models, whose word-occurrence clouds interleave. Figure~\ref{fig:gallery} shows a representative UMAP of the final-layer activations of DINOv2 for three families, dog, fish and building, with their children, and Figure~\ref{fig:eight} the same three families in three more vision encoders and three language models. The measurements that follow sample parent-child edges across the full tree, each read against its null (Tables~\ref{tab:output}, \ref{tab:outputllm2}).

\begin{figure}[t]
\centering
\includegraphics[width=0.9\linewidth]{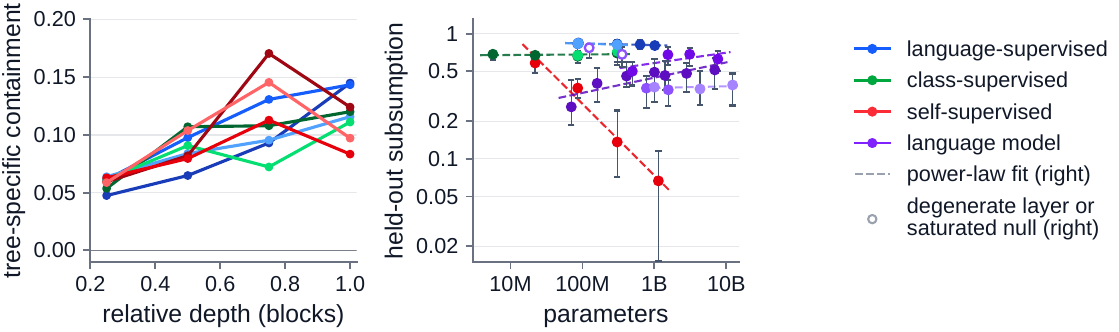}
\vspace{-0.25cm}
\caption{{\textbf{Tree-specific nesting grows with depth, and only DINOv2 loses its readout with size.} (Left) Tree-specific containment across relative depth in the vision encoders, one line per encoder. (Right) Held-out subsumption at the output against parameter count on logarithmic axes, one set of points and one dashed power-law fit per family. Colors mark the training target and tones the models or families within it. Hollow markers are degenerate layers or saturated nulls.}}
\vspace{-0.5cm}
\label{fig:depthsize}
\end{figure}

\textbf{Both signatures are present at the output.} For $250$ parent-child edges per network and layer we compute held-out containment against the dimension-matched random subspace and against the shuffled pairing, and held-out subsumption against the rate-matched unrelated concept (Table~\ref{tab:output} for the vision encoders and Table~\ref{tab:outputllm2} for the language models). Every large network nests its concept subspaces, and in every vision encoder and in most language models the parent's feature fires on the child far more often than an unrelated concept of the same frequency does, the exceptions being residual streams whose rate-matched null is itself large (Figure~\ref{fig:depthsize}, right; Table~\ref{tab:scaling}). {In every vision encoder held-out containment exceeds its random null with intervals clear of it, and a child sits measurably deeper inside its own parent than inside a random other concept, with intervals clear of zero in every encoder.} Subsumption shows the texture the hypothesis predicts. Parents fire more often than their children, the child's own direction explains more of a child instance's norm than the parent's does, and if the child fires the parent fires. The nesting is not specific to WordNet. An independent biological taxonomy over the same images, the NCBI classification \citep{schoch2020} matched by Latin binomials, nests as strongly as WordNet on the same species at the family and order ranks, and less for its broadest taxa (Appendix~\ref{app:competing}). An unrelated concept matched to the parent in similarity to the child, rank, sample count and depth contains the child almost as well in the trained networks, so the nesting there follows semantic similarity, which the taxonomy organizes as a tree (Appendix~\ref{app:details}).
The table also shows the pattern the rest of this section explains. Held-out containment is of similar size in every vision encoder, while the subsumption readout ranges from nearly absent to nearly complete. The next three paragraphs vary depth, training target and size to see what moves each of the two.

\textbf{{Effect of depth.}} We repeat the containment measurement at five relative depths of every encoder, each time against the random subspace and against the shuffled pairing, so that the raw number splits into a generic part (any concept inside any other) and a tree-specific part (the child's own parent minus a random other concept). The tree-specific part survives to the output in every encoder, while the generic overlap between concepts fades. Read naively, nesting is high in early layers and falls toward the output in every vision model. The shuffled pairing shows that this decline is almost entirely generic. Early in a network any concept's subspace sits inside any other's, and it is this shared overlap that fades with depth. The tree-specific part behaves in the opposite way, as it did in the toy (Figure~\ref{fig:depthsize}, left). It grows from the first blocks through the second half of every network and remains at the output in every encoder profiled in the figure. Among them, the language-supervised and class-supervised encoders rise to the output, and the self-supervised DINOv2 family peaks at about three-quarters depth and eases off, as do the AugReg ViTs and SigLIP~2 outside the figure. The geometry is therefore not discarded with depth. What changes is how much of the overlap between concepts is generic and how much is the tree. Whether the parent's feature still fires when the child's does at the output turns out to depend on the training target, which we examine next.

\textbf{Effect of language.} We compare the three training targets at the final layer on the readout of the geometry, held-out subsumption (does the parent's feature still fire when the child's does?), and we run paired per-edge tests between every language-supervised and every non-language encoder on identical WordNet edges (Table~\ref{tab:output}, and Figure~\ref{fig:depth} in Appendix~\ref{app:size}). Language supervision keeps the parent firing on the child at the output, class labels keep part of that readout, and self-supervision loses most of it. The three language-supervised encoders of the paired test (CLIP, SigLIP and OpenCLIP, from different groups, data and losses) sit at the top, the class-supervised ViTs in the middle, and the self-supervised DINOv2 family at the bottom, after peaking mid-network. On identical WordNet edges every paired comparison between a language-supervised and a non-language encoder is positive, on subsumption and on containment alike. One qualification follows from the shuffled-pairing control. The containment part of that gap is mostly generic overlap, which is higher in the language-supervised outputs, and the tree-specific edge is small. Text alignment therefore pushes the output toward subspaces that are readable, and its effect is an effect on the readout more than on the nesting itself. The language-supervised models differ from the others in training data as well as in objective, so we describe the finding as an effect of language-supervised training, the objective-plus-data package \citep{muttenthaler2023}. In the one controlled comparison available, a ViT-B trained on the same images with and without captions \citep{mu2022}, captions raise the readout and not the nesting, and the vision towers of multimodal language models keep the nesting of the encoders they start from (Appendix~\ref{app:details}). The existing models rule out the simplest data-side explanation, since DINOv2 is trained on web-scale curated images without language and loses the readout nevertheless.

\begin{table}[t]
\centering
\small
\renewcommand{\arraystretch}{1.2}
\setlength{\tabcolsep}{9pt}
\definecolor{cSelf}{HTML}{e7000b}
\definecolor{cClass}{HTML}{00a63e}
\definecolor{cLang}{HTML}{155dfc}
\begin{tabular}{l l c c c}
\toprule
network & training target & year & \shortstack{held-out\\containment} & \shortstack{subsumption\\$P(\text{parent}\mid\text{child})$} \\
\midrule
DINOv2 B & \textcolor{cSelf}{self-supervised} & 2024 & \cellcolor{cSelf!19}0.23 & \cellcolor{cSelf!26}0.38 \\
ViT B & \textcolor{cClass}{class-supervised} & 2021 & \cellcolor{cClass!19}0.23 & \cellcolor{cClass!40}0.67 \\
AugReg ViT B & \textcolor{cClass}{class-supervised} & 2022 & \cellcolor{cClass!17}0.20 & \cellcolor{cClass!38}0.65 \\
CLIP B/16 & \textcolor{cLang}{language-supervised} & 2021 & \cellcolor{cLang!24}0.34 & \cellcolor{cLang!47}0.83 \\
OpenCLIP B/32 & \textcolor{cLang}{language-supervised} & 2023 & \cellcolor{cLang!24}0.33 & \cellcolor{cLang!48}0.84 \\
SigLIP B/16 & \textcolor{cLang}{language-supervised} & 2023 & \cellcolor{cLang!26}0.38 & \cellcolor{cLang!46}0.80 \\
SigLIP 2 B/16 & \textcolor{cLang}{language-supervised} & 2025 & \cellcolor{cLang!27}0.40 & \cellcolor{cLang!46}0.80 \\
\bottomrule
\end{tabular}
\caption{\textbf{Both measurements at the output of seven vision encoders, one per family.} Held-out containment and subsumption, ordered by year inside each training target, with cells shaded in the target's color in proportion to their value.}
\label{tab:output}
\vspace{8pt}
\definecolor{cLM}{HTML}{7f22fe}
\begin{tabular}{l c c c}
\toprule
network & year & \shortstack{held-out\\containment} & \shortstack{subsumption\\$P(\text{parent}\mid\text{child})$} \\
\midrule
GPT-2-large & 2019 & \cellcolor{cLM!18}0.21 & \cellcolor{cLM!25}0.37 \\
Pythia-410M & 2023 & \cellcolor{cLM!20}0.26 & \cellcolor{cLM!30}0.47 \\
Qwen2.5-1.5B & 2024 & \cellcolor{cLM!22}0.30 & \cellcolor{cLM!40}0.69 \\
Llama-3.1-8B & 2024 & \cellcolor{cLM!18}0.21 & \cellcolor{cLM!28}0.44 \\
Gemma-2-2B & 2024 & \cellcolor{cLM!24}0.33 & \cellcolor{cLM!24}0.34 \\
Gemma-3-1B & 2025 & \cellcolor{cLM!19}0.24 & \cellcolor{cLM!26}0.37 \\
\bottomrule
\end{tabular}
\caption{\textbf{The same measurements at the output of six language models, one per family.} Ordered by year, shaded in proportion to their value.}
\vspace{-0.5cm}
\label{tab:outputllm2}
\end{table}

\textbf{Effect of scale.} Within each training target we follow a ladder of sizes inside one family (for example DINOv2 from small to giant, the AugReg ViTs from tiny to large, or OpenCLIP on one dataset from B/32 to g/14), together with the two standard ViT sizes, and we fit a power law in the parameter count to tree-specific containment and to held-out subsumption at the output, with a cluster bootstrap over parents and a paired comparison of the largest and the smallest model on the same edges (Figure~\ref{fig:depthsize}, right, and Appendix~\ref{app:size}). Size changes the nesting little and changes the readout only where the training target lets it. In the language models, tree-specific containment is flat or nearly so over two orders of magnitude, with Gemma 3 the one family whose fitted decline is clear of zero. In the vision encoders it eases slowly at the output as models grow, by roughly a fifth to a third for ten times the parameters, and at a matched relative depth the decline disappears in DINOv2 and in both CLIP families, so it is largely an effect of the larger models being deeper, while the AugReg ladder keeps its decline at the output and at the matched depth. Held-out subsumption falls steeply with size under self-supervision, by an order of magnitude from DINOv2 small to giant, and the small model reads out best. It holds under class labels, under language supervision and in Gemma 3, and it rises slightly with size in Pythia and Qwen2.5. At a matched relative depth the self-supervised readout is flat, so the larger DINOv2 models lose it in their final layers rather than never having it. The tree rebuilt from activations is as good in the largest model of a ladder as in the smallest (Appendix~\ref{app:size}). Scale therefore neither creates the geometry nor removes it. It amplifies what the training target does to the readout, in line with the finding that objective and data rather than scale drive the human alignment of vision representations \citep{muttenthaler2023}. We now check the language models more closely, where the same reasoning makes a prediction.

\textbf{Language models carry the same two signatures.} We measure containment at every stored layer and subsumption at five relative depths on the twenty language models in Appendix~\ref{app:coverage}. Because residual streams are dominated by high-variance directions, we score containment against the shuffled pairing as well as against the isotropic random subspace, and repeat all analyses with each dimension divided by its standard deviation. Both signatures are present, but the isotropic null substantially overstates tree-specific containment. Against a dimension-matched random subspace, held-out containment appears large (Table~\ref{tab:outputllm2}). That null is isotropic and residual streams are not, so a child sits inside a random other concept's subspace almost as well as inside its parent's. Against the shuffled pairing the tree-specific part is real, with intervals clear of zero in most models, but an order of magnitude smaller. In the most anisotropic final layer, GPT-2-medium, any concept contains any other and nothing can be read. Subsumption is the more robust signature here and stays above its rate-matched null in every model whose null does not saturate, and clear of it in most. Tree-specific containment is a few hundredths at most. It is nil in the early and middle layers of GPT-2, most Pythia sizes and Qwen2.5, and flat at that level through Llama, Gemma and the larger Pythia models. We keep the correction in the main text because the isotropic null is the field's default. Language models thus behave as a text target predicts. They nest, weakly but specifically, and they keep the parent firing on the child. Seven models released in 2026, from the Qwen3.5 and Gemma~4 families, show both signatures at the same level (Appendix~\ref{app:details}).

{\textbf{The geometry of hierarchy.} Given each concept's members but none of the edges, a containment rule rebuilds much of the WordNet tree, about as well as a baseline built from similarity and concept size, so we report the reconstruction as descriptive (Appendix~\ref{app:details}). A linear probe trained to identify a parent concept also recognizes unseen subclasses, achieving more than ten times chance accuracy in vision encoders and approximately four times chance accuracy in GPT-2 (Appendix~\ref{app:competing}). Across vision encoders, a stronger readout goes with better transfer of a parent classifier to subclasses it never saw (Appendix~\ref{app:details}).}

\vspace{-0.25cm}
\section{Discussion and Conclusion}
\label{sec:conclusion}
\vspace{-0.25cm}

We empirically studied representation hierarchy across toy transformers, vision encoders under three objectives, and language models using two metrics. Across architectures, child concepts consistently vary along directions spanned by their parents, and parent features activate on child inputs. This nesting follows both a semantic and a biological taxonomy of the same images, persists or strengthens toward output, and remains stable across scale.
 It forms nested linear spans whose concept-cloud curvature carries no additional hierarchy. Other proposed geometric structures---boxes and order embeddings~\citep{vendrov2016,vilnis2018}, entailment cones~\citep{ganea2018}, and coordinate prefixes~\citep{kusupati2022}---fail the controls, while norm-as-depth~\citep{nickel2017} survives only as a coarse heuristic (Appendix~\ref{app:competing}, Appendix~\ref{app:manifold}).

The networks differed in how much of this structure their output keeps readable. Language-supervised encoders keep the parent's feature firing on the child, class-supervised encoders keep part of it, and self-supervised encoders lose most of it, more so in larger models. Language models keep both a weak but tree-specific nesting and the parent's firing on the child. We hypothesize that the training target explains these differences. A text embedding or a next-token distribution carries a hierarchy of its own, since the contexts of \emph{beagle} are a subset of the contexts of \emph{dog} \citep{geffet2005}. Concurrent recent work shows that hierarchical geometry can emerge from such co-occurrence statistics alone \citep{nava2026}, so fitting these targets may keep the parent readable. One-hot labels carry no such structure, and cross-entropy over mutually exclusive classes drives class means toward an equiangular frame in which every pair of classes is equally far apart \citep{papyan2020}. Self-supervised objectives reward spreading instances apart, through the uniformity term of contrastive learning \citep{wang2020} or the regularizer that spreads the features of DINOv2 within a batch \citep{oquab2023}, and none of them has a target that carries the hierarchy. The hypothesis echoes psychology, where verbal labels organize perceptual categories \citep{lupyan2012,lupyanward2013,boutonnet2015,suffill2024}, and neuroscience, where language supervision yields better models of high-level visual cortex \citep{Wang2023}. Beyond the self-supervised caption comparison of Section~\ref{sec:large} \citep{mu2022}, a direct test adding captions or a hierarchy-aware loss \citep{bertinetto2020} to a class-supervised encoder remains future work.

Two practical implications follow. First, because hierarchy resides in concept variation spans, probes~\citep{alain2017}, steering vectors~\citep{turner2023activation,zou2023}, and featurizers~\citep{bricken2023} should target nested spans rather than rigid box or prefix geometries. Second, evaluating subspace containment in residual streams requires shuffled parent--child controls alongside isotropic nulls to avoid overstating hierarchy. Appendix~\ref{app:tgsae} takes a first step toward building this geometry into sparse autoencoders, with a coarse-to-fine dictionary that makes the tree readable from its latents.

Subspace nesting also suggests safety monitors could operate at the category level rather than cataloging single inputs, as internal monitors~\citep{burns2023,zou2023} can generalize to unseen subclasses. Still, caution is warranted because data-driven semantic structures may allow atypical harms to evade family monitors, so family-level oversight must be validated on held-out subcategories.

\textbf{Limitations.} Shared concept samples mean model evaluations are independent, but concept draws are not. The comparison with a biological taxonomy covers roughly 100 species matched between WordNet and NCBI.
 Scaling ladders span three to seven models per family, and only Pythia and AugReg ViTs fix both data and recipe (OpenCLIP fixes only data), making scaling trends descriptive rather than causal. Language-model final layers are anisotropic, so containment is reported strictly as tree-specific excess over matched controls. Finally, our metrics characterize linear spans; internal non-linear geometry is probed only via the curvature tests in Appendix~\ref{app:manifold}.

\subsection*{Acknowledgments and Funding}
This work was supported by Neuromatch through the AI Sentience Scholars Program. A.M.L. is supported by Coefficient Giving and the RCC-Harvard Fellowship.

\subsection*{AI use statement}
Generative AI tools were used to assist with coding and to proofread the paper. All code and text were verified by the authors, who take responsibility for the final content of this work.

\bibliographystyle{iclr2027_conference}

\appendix
\newpage
\section{Additional Method Details}
\label{app:details}
\label{app:robust}
\label{app:sensitivity}
\label{app:toy}
\label{app:poly}
\textbf{Controls in detail.} Each measurement must be high if the hypothesis holds, and a reading at its null rules the hypothesis out for that network. {The \emph{held-out parent} is not a control but the definition of the measurement. In every real dataset the parent's samples contain the child's, so a parent estimated from all of its members contains the child by construction, and we therefore estimate the parent from its other children only, which turns containment into a question of generalization, whether the parent's span recovers the variation of a child it was not built from.} The results in this paper are held out unless saying the opposite, and the held-out statement is the stronger one, since a parent subspace built from some children contains a child it has never seen. The \emph{dimension-matched random subspace} control compares every containment with a random subspace of exactly the child's dimension, since two random subspaces already overlap by chance and more so when they are large. The \emph{rate-matched non-ancestor} control compares subsumption with unrelated concepts matched in firing rate to the parent, since a frequent unrelated concept can fire on almost everything. {The null is the mean firing on the child of the five concepts closest in background firing rate to the held-out parent, none of them the child, an ancestor or a descendant of it, so it involves no random draw.}
 The \emph{shuffled pairing} control subtracts a measurement's value under a shuffled pairing of the same concepts, which leaves its tree-specific content. {It is computed for containment. Each child is paired with the held-out subspaces of three other parents of the same network and layer, none of them an ancestor of the child, and the mean of the three is subtracted.} Uncertainty is reported with cluster bootstrap over parent concepts, since edges sharing a parent are not independent, with $95\%$ intervals throughout. Per network and layer we sample $250$ edges, up to $400$ activations per concept, and a background of $20{,}000$ activations for firing rates. The literature has proposed other pictures of hierarchy (depth as norm, entailment cones, boxes, coordinate prefixes). Appendix~\ref{app:competing} derives a measurement for each, shows on synthetic activations that each responds only to its own picture, and finds that none of them survives in trained toys or in real networks, so the main text stays with the two measurements of Section~\ref{sec:formulation}.

{\textbf{Language concepts.} The language concepts are the nodes of the same ImageNet WordNet tree as in vision. A concept's words are its single-word WordNet lemmas, lower-cased. Multiword lemmas are not used. We split the first $300$ million characters of WikiText-103 \citep{merity2017} into $2.1$ million sentences of $30$ to $400$ characters. We then search them for exact whole-word matches without lemmatization, so a plural does not match its singular. We keep up to $30$ matching sentences per concept, drawn at random, and drop the concepts with fewer than $5$. This leaves $1{,}151$ concepts and $31{,}369$ occurrences. No sense filtering is applied. A word shared by several concepts ($84$ words) counts for each of them. A sentence that uses another sense of a word is also kept, for example \emph{jaguar} in a sentence about the car maker. Each occurrence is a member of the concept whose word it contains and of every ancestor of that concept. A parent's members are therefore its own sentences together with all the sentences of its descendants. The held-out parent is built exactly as in vision. It drops the sentences of the child and of its descendants, and it keeps the parent's own sentences and those of its other children. Unlike an image, a sentence can name the parent itself (a sentence about mammals is not a sentence about dogs). Such sentences are a median of $8\%$ of a held-out parent's members (mean $29\%$). A concept enters the analysis with at least $30$ members ($1{,}177$ concepts). An edge enters when its held-out parent has at least $30$ members ($1{,}047$ edges, of which $250$ are drawn per layer). A leaf has at most $30$ sentences, so a leaf child is estimated from exactly $30$ and its subspace has at most $29$ dimensions. The shuffled pairing uses the same child subspace, so the noise of this estimate enters the measurement and the control alike. A sentence's activation is the mean over the tokens that overlap the matched word, with sentences truncated to $64$ tokens. When no token overlaps the word, the nearest token is read (just over $1\%$ of the occurrences). With parents built from the occurrences of their own words only, tree-specific containment stays clear of zero in all nineteen models with a usable final layer ($0.013$ to $0.018$, the level of pooled parents cut to the same number of occurrences), and in sixteen of them once ambiguous and shared words are removed. The own-word parent's feature fires on the child above its null but rarely ($0.08$ against $0.03$), so most of the size of the language-model readout comes from the descendants' occurrences.}

\textbf{Sensitivity to analysis hyper-parameters.} Varying the PCA variance threshold ($0.85$ to $0.95$), the dimension cap ($40$ to $120$), the per-concept sample budget ($200$ to $600$) and the firing threshold ($0.25$ to $0.75\times$ margin) one factor at a time changes no conclusion. Held-out containment stays $2.3$ to $3.5\times$ its null on DINOv2 and an order of magnitude above it on Qwen, and the firing margin over its rate-matched null persists at every threshold. The estimator of the subspace does not matter either. With five other estimators (PCA at a fixed rank of $8$ to $32$, a shrinkage covariance, a split-half estimate, and factor analysis with the dimension of PCA or with the number of factors chosen by held-out likelihood), held-out containment stays above its random null and its tree-specific part clear of zero in all eight networks tested (the toy, four vision encoders and three language models). Factor analysis keeps fewer dimensions and finds the leading directions of PCA, and the ranking of the networks shifts when very few dimensions are kept, so the result rests on the linear spans of the concepts and not on PCA itself. Between two halves of its own samples a concept's subspace is contained at only $0.23$ to $0.34$ in the real networks ($0.58$ in the toy), so held-out containment well below one is the finite-sample level. The two directions of containment differ by the ratio of the two dimensions, $\Cin(p \subset c) = \Cin(c \subset p)\,d_c/d_p$, so no claim rests on the asymmetry.

\textbf{Hierarchy and similarity.} For each edge we take an unrelated concept matched to the held-out parent in similarity to the child (cosine of means within $0.02$), depth in the tree, sample count and subspace dimension. Against an unrelated parent matched in rank and sample count only, the parent's advantage in containment is clear of zero in every network. Over the fully matched decoy it is $0.000$ in the language-supervised and class-supervised encoders (group medians), $0.011$ in DINOv2, $0.003$ in the language models and $0.03$ to $0.09$ in the toys. In trained networks the nesting therefore follows semantic similarity, which the taxonomy organizes as a tree, while in the toys the parent beats every equally similar concept.

{\textbf{Toy data and training.} The toy tree is the WordNet noun hierarchy below \emph{entity} ($74{,}374$ concepts), made a tree by keeping each concept's shortest-path parent. Each training row picks a leaf at random. Its row of $Z$ marks that leaf and all of its ancestors ($3$ to $19$ concepts, $9.1$ on average). The input is $X = ZW$, where $W$ has $165$ columns and independent $\mathcal{N}(0, 1/165)$ entries. There is no noise term except in the noisy variant, which adds Gaussian noise with $0.3$ times the standard deviation of $X$. A linear map turns each input into eight tokens of width $256$, and a class token is prepended. Every sub-block is a pre-norm residual branch whose gate starts at $10^{-9}$. Every toy is trained on $800{,}000$ of one million rows (the rest for validation) with a multi-label binary cross-entropy (positive weight capped at $100$). The toys differ only in their labels and inputs. The forty-layer toy has twenty blocks, each an attention and a feed-forward sub-block, and is trained for $30$ epochs on the full ancestor closure. The eight-layer variants have four blocks and train for at most $20$ epochs, stopping once the top-$k$ $F_1$ reaches $0.9$. Their labels are the deepest concept of each row (leaf labels), its two deepest concepts (leaf and parent labels), its four deepest concepts, or the full closure with noisy inputs. The leaf-label variant keeps the tree in the inputs and removes it from the labels, since it never sees an ancestor. The no-hierarchy control changes both. Each of its rows is a random set of concepts of the same size, drawn without the tree. This set is both the input code and the label, so neither the inputs nor the labels carry the tree. We read the class token at every stored layer on $50{,}000$ rows. A stored layer is the residual stream after one attention or feed-forward sub-block. The first stored layer therefore follows one attention sub-block, and the input itself is not stored. At initialization every gate is $10^{-9}$, so an untrained network gives every input the same class token, to one part in a billion. The baseline for geometry inherited from the data is therefore the input $X$ itself. In every toy a concept's members are the rows of its descendants, so all toys but the independent-label control are measured on the same concepts and edges.}

\textbf{Toy training schemes.} Held-out containment (against the dimension-matched null) for toy transformers trained with different supervision is $0.79$ ($0.02$) for leaf labels only, $0.78$ ($0.04$) for parent labels, $0.76$ ($0.08$) for the four deepest concepts, $0.81$ ($0.09$) for the noisy variant and $0.68$ ($0.18$) for the forty-layer model of the main text trained on the full tree. A model trained on independent random labels cannot be evaluated with tree masks, because any two random unions of one distribution trivially contain each other (containment $0.998$). The correct null there is the shuffled pairing, and a flat-label toy encoder reads near zero on every signature (Figure~\ref{fig:grid}). This saturation caution is why every containment number in the paper is paired with a matched null.

\textbf{Tree reconstruction.} The rule receives the members of each concept with at least $30$ members, which the taxonomy supplies, and none of the edges. For each concept $c$ we compute its mean, the norm of that mean and its subspace, from up to $400$ members (up to $800$ for DINOv2-B and Qwen2.5-1.5B). The candidate parents of $c$ are its $30$ nearest concepts by the cosine of their means, plus the $10$ most similar concepts with a smaller mean norm. The rule attaches $c$ to the candidate $j$ with the largest $\Cin(c \subset j)$ among those with a smaller mean norm than $c$, since general concepts sit closer to the global mean. Nothing is fitted. Following parents to a root gives the predicted ancestors of $c$, and ancestor-$F_1$ compares them with its true ancestors. In the toy, DINOv2-B, CLIP-B and Qwen2.5-1.5B the rule reaches $0.88$, $0.78$, $0.74$ and $0.58$, against $0.88$, $0.70$, $0.71$ and $0.62$ for a baseline that attaches each concept to its most similar concept with more members. With every candidate estimated without the child's samples, both fall to the same level ($0.22$ to $0.45$ against $0.26$ to $0.50$). The reconstruction is thus about as accurate as this baseline, and we report it as descriptive.

\textbf{Multiple parents.} For WordNet concepts with several parents (for example \emph{whale} under both \emph{mammal} and \emph{aquatic animal}, about 37 concepts), the child nests robustly in its dominant parent, and a small second-parent signal survives similarity-matched decoys ($1.26$ to $1.30$ times, replicated across four language models from three families and seven layers). Polysemy (one word, several senses) shows no subspace signature. Senses are read from context, not stored as nested subspaces. Given the small concept sample, we report both as exploratory.

\textbf{Further models and multimodal comparisons.} Seven language models released in 2026, Qwen3.5 from 0.8B to 9B \citep{qwen2026} and Gemma~4 from 2B to 12B \citep{gemma2026}, show both signatures at the output at the level of the models of the main text (tree-specific containment $0.04$ to $0.05$ with every interval clear of zero, and held-out subsumption clear of its rate-matched null). Untrained twins of the twenty language models, fed the same sentences, read about half of the trained tree-specific containment (median $0.023$ against $0.050$), training adds to it in eighteen of nineteen models, and their readout is zero. One ViT-B/16 trained on the same images with and without captions \citep{mu2022} gains readout with captions ($0.06$ to $0.07$, intervals clear of zero) and no tree-specific containment ($-0.02$ and $-0.01$). The vision towers of four multimodal models, PaliGemma, PaliGemma~2 and LLaVA-OneVision at 0.5B and 7B \citep{beyer2024,steiner2024,li2024llava}, keep the tree-specific containment of the SigLIP encoders they start from (paired change within $0.03$, slightly higher in LLaVA-OneVision). Their readout is unchanged in both PaliGemma towers and lower in both LLaVA-OneVision towers, whatever the size of the language model. Across $43$ vision encoders, a higher readout goes with better transfer of a linear parent classifier to subclasses left out of its training (rank correlation $0.38$ $[0.12, 0.59]$, also beyond leaf accuracy), which containment does not predict.

\subsection{Networks and Coverage}
\label{app:coverage}
\begin{table}[h]
\centering
\footnotesize
\begin{tabular}{p{5.2cm} p{2.3cm} p{2.2cm} p{2.4cm}}
\toprule
\textbf{Networks} & \textbf{Training target} & \textbf{Width} & \textbf{Layers analyzed} \\
\midrule
toy transformers (six, trained on the full tree, and on leaf-only, parent, four-deepest-concept, noisy and independent random labels)
& tree labels (synthetic) & 256 & 5 of 40 (full), final (variants) \\[1pt]
DINOv2 small / base / large / giant \citep{oquab2023} & self-supervised & 384 / 768 / 1024 /
1536 & 5 each \\[1pt]
AugReg ViT tiny / small / base / large \citep{steiner2022} & class labels (21k then 1k) & 192 / 384 / 768 / 1024 & 5 each \\[1pt]
ViT base / large \citep{dosovitskiy2021} & class labels (1k) & 768 / 1024 & 5 each \\[1pt]
OpenCLIP B/32, B/16, L/14, H/14, g/14 on LAION-2B \citep{cherti2023} &
image-text contrastive & 768 / 768 / 1024 / 1280 / 1408 & 5 each \\[1pt]
CLIP B/32, B/16, L/14 \citep{radford2021}, SigLIP \citep{zhai2023}, SigLIP~2 \citep{tschannen2025} &
image-text contrastive & 768 / 768 / 1024 / 768 / 768 & 5 each \\[1pt]
Pythia 70M to 6.9B (seven sizes) \citep{biderman2023} & next token & 512 to 4096 & 7 each (5 for subsumption) \\[1pt]
Qwen2.5 0.5B / 1.5B / 3B / 7B \citep{yang2024} & next token & 896 / 1536 / 2048 / 3584 & 7 each (5 for subsumption) \\[1pt]
GPT-2 small / medium / large / XL \citep{radford2019} & next token & 768 / 1024 / 1280 / 1600 & 7 each (5 for subsumption) \\[1pt]
Llama-3.1-8B \citep{grattafiori2024}, Gemma-2-2B \citep{gemma2024}, Gemma-3-1B / 4B / 12B \citep{gemma2025} & next token & 4096 / 2304 / 1152 / 2560 / 3840 & 7 each (5 for subsumption) \\
\bottomrule
\end{tabular}
\caption{\textbf{The networks.} Layers are sampled at fixed relative depths from input to output, and ``final'' denotes the last stored layer only. The size ladders were added for the effect-of-size study. The toy trained on independent random labels is the no-hierarchy control.}
\label{tab:networks}
\end{table}

The full evaluation suite (nested subspaces, subsumption, and the prefix, norm, box and tree-distance detectors, all held out with cluster-bootstrap intervals) covers all 46 networks, and the shuffled-pairing control covers all but two toy variants. The more expensive analyses ran on subsets, always including at least one model of each training target. Each analysis names its networks where it is reported.

\section{The Other Pictures of Hierarchy}
\label{app:competing}
The main text follows the nested subspace hypothesis. Several literatures assume
other pictures of how a network could lay out concept hierarchy. Each is a
\emph{model} in the scientific sense, a committed claim about geometry, and
each implies a \emph{signature}, a statistic that must be high if the model
holds. Table~\ref{tab:models} lists them with their origin and verdict under the
controls of Section~\ref{sec:models}. The remaining signatures are rank
correlations (norm against tree depth, prefix energy against tree depth, tree
distance against embedding distance) or box-containment rates.

\begin{table}[h]
\centering
\footnotesize
\begin{tabular}{p{2.2cm} p{3.1cm} p{3.4cm} p{1.9cm}}
\toprule
\textbf{Model} & \textbf{Origin} & \textbf{Signature (what must be high)} &
\textbf{Verdict} \\
\midrule
\textsc{M1} No structure & null model &
nothing, every signature at its null & refuted \\[2pt]
\textsc{M2} Depth as norm & hyperbolic / Poincar\'e embeddings
\citep{nickel2017} & depth in the tree correlates with activation
norm & partial, heuristic \\[2pt]
\textsc{M3} Nested cones & entailment cones \citep{ganea2018} &
child's cone inside parent's cone & baseline in real models \\[2pt]
\textsc{M4} Box containment & order / box embeddings
\citep{vendrov2016,vilnis2018,li2019} & child's axis-aligned box inside
parent's box & \textbf{absent} \\[2pt]
\textsc{M5} Coordinate prefixes & Matryoshka representations
\citep{kusupati2022} & discriminative variance moves to later coordinates
with depth & \textbf{absent} \\[2pt]
\textsc{M6} Ultrametric distance & hierarchical clustering and taxonomy readouts
\citep{kusupati2021llc} & tree distance recoverable from pairwise distances &
partial (generic) \\[2pt]
\textsc{M7} \textbf{Nested subspaces} & this work, and the subspace analyses of
\citet{park2024} & child's PCA subspace inside parent's PCA subspace &
\textbf{alive everywhere} \\[2pt]
\textsc{M8} \textbf{Subsumption firing} & \citet{sanderson1999}, distributional
inclusion \citep{weeds2003,geffet2005,kotlerman2010}, box probabilities
\citep{vilnis2018}, tree-structured sparsity \citep{jenatton2010} &
$P(\text{parent fires} \mid \text{child fires})$ high, converse low &
\textbf{alive everywhere} \\
\bottomrule
\end{tabular}
\caption{\textbf{Pictures of hierarchy proposed in the literature}, the signature each implies, and its verdict under the controls of Section~\ref{sec:models}. \textsc{M8} is probabilistic rather than geometric, the subsumption definition of \citet{sanderson1999} and of the Distributional Inclusion Hypothesis. \textsc{M4} and \textsc{M5} are stated in the network's own coordinate basis.}
\label{tab:models}
\end{table}

\textbf{A biological taxonomy nests too.} An independent biological taxonomy over the same images, the NCBI classification \citep{schoch2020} matched by Latin binomials ($103$ species, $310$ taxa), tests whether the nesting follows only the semantic tree or any tree that groups similar species. Against the shuffled pairing, NCBI nests in four vision encoders (DINOv2-B, ViT-B, CLIP, SigLIP) by $+0.05$ to $+0.13$ at the family rank and $+0.12$ to $+0.14$ at the order rank, about as much as WordNet over the same species and with the same estimation quality (every held-out parent with at least $150$ samples), which reads $+0.12$ to $+0.15$. The nesting weakens at the class rank ($+0.02$ to $+0.07$) and vanishes at the phylum rank ($-0.03$ to $0.00$), whose taxa group the most dissimilar species. Both taxonomies thus nest where they group similar species.

\begin{figure}[h]
\centering
\includegraphics[width=0.495\linewidth]{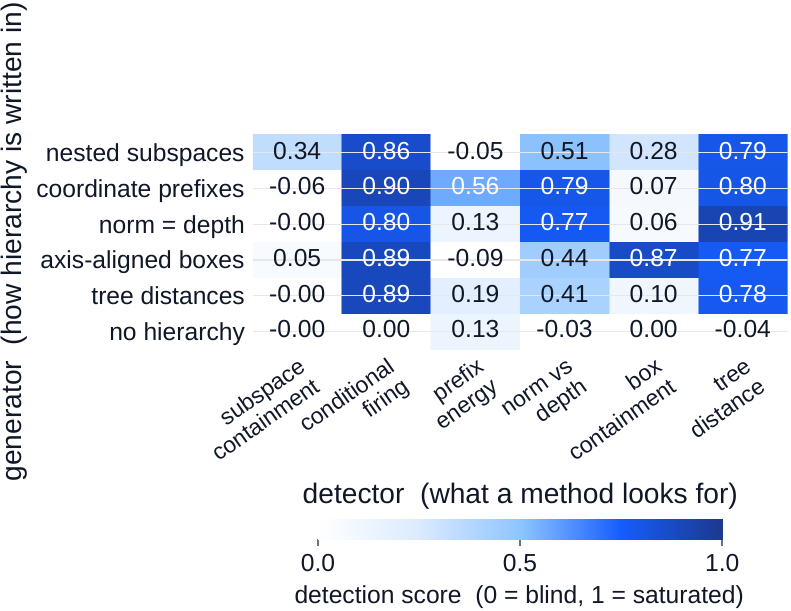}\hfill
\includegraphics[width=0.49\linewidth]{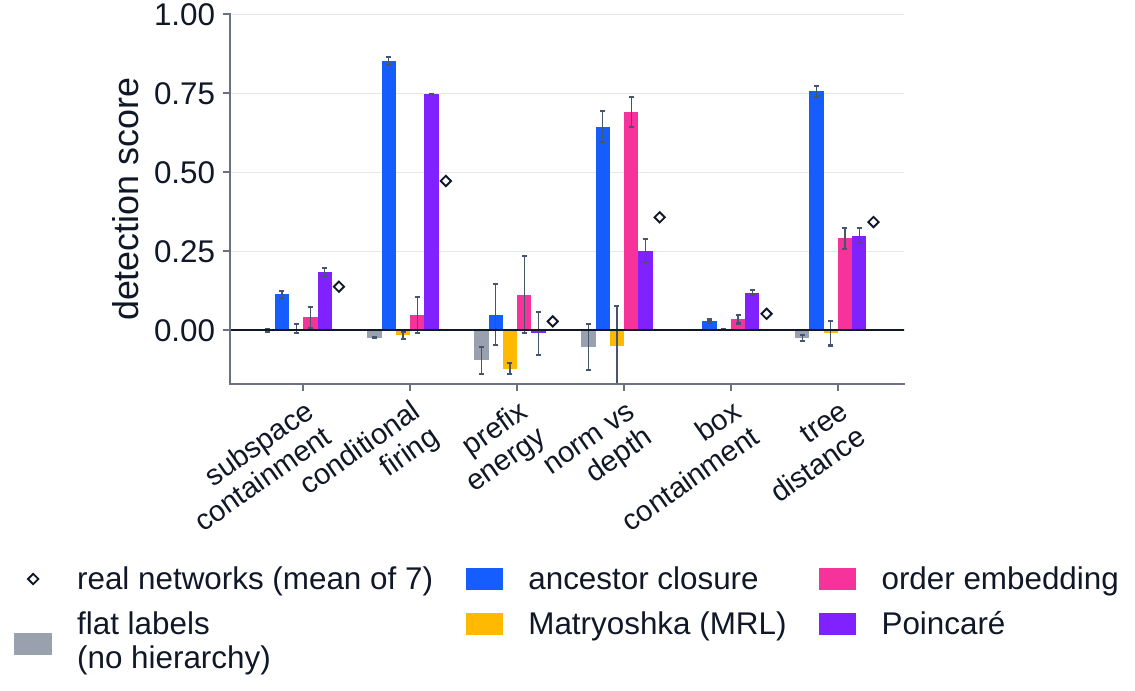}
\caption{\textbf{Which signature sees which picture.} (Left) Each signature measured on synthetic activations in which hierarchy is written in as each of the six pictures. (Right) The same signatures on toy encoders trained under each literature objective, with diamonds marking the average of the real networks.}
\label{fig:grid}
\end{figure}

\textbf{Signatures are specific.} On synthetic activations in which hierarchy
is written in six different ways (12 seeds), subspace containment responds only
to nested subspaces, box containment only to boxes, and prefix energy only to
prefixes. Subsumption firing and tree distance respond to any hierarchy, and
the no-hierarchy control reads near zero for every signature (Figure~\ref{fig:grid},
left). Encoders trained under each literature's actual objective reproduce the
pattern, and the profile of real networks matches ancestor-closure supervision
and no other objective (Figure~\ref{fig:grid}, right).

\textbf{On real activations} (seven models, three seeds each) the prefix and box signatures read $\approx 0$ in
every model, strict cone nesting sits at its random baseline
(see the strict-cones paragraph below), norm-as-depth is present ($0.19$ to $0.50$), and
subsumption firing is the largest signal everywhere. Rebuilding the WordNet
tree under each picture's own rule makes the verdicts concrete. Prefix and box rules recover almost nothing
(ancestor-$F_1$ $0.05$ to $0.26$ against $0.58$ to $0.88$ for containment). The
norm rule is the runner-up, but given its real machinery (hyperbolic MDS of the
same activation similarities into a Poincar\'e ball of dimension $8$ or $32$,
decoded by its own norm and cone rules) it collapses to an ancestor-$F_1$ of
$0.02$ to $0.05$ (against $0.58$ to $0.88$ for containment),
so what survives of \textsc{M2} is the raw norm as a depth heuristic, not
hyperbolic geometry.

{\textbf{A parent probe on unseen subclasses.} We take the $30$ parents with the most children, among parents with at least three children of at least $30$ samples each. A third of each parent's children is held out (at least one). A multinomial logistic regression ($C=1$) on centered, unit-norm activations learns to name the parent from up to $400$ samples of its other children. It is tested on up to $150$ samples of the held-out children, which it has never seen. It is also tested on $150$ unused samples of the children it was trained on, over three random splits. Chance is $1/30 \approx 0.033$, and the largest class holds $0.034$ of the test samples in vision and $0.039$ to $0.041$ in GPT-2. At the output, accuracy on unseen children is $0.34$ in DINOv2-B, $0.35$ in ViT-B, $0.37$ in OpenCLIP B/32 and $0.39$ in SigLIP and in CLIP B/16. This is ten to twelve times chance, against $0.58$ to $0.67$ on the children it was trained on. In GPT-2 it is $0.15$ from the third layer to the last, four and a half times chance, against $0.42$ on trained children. In the vision encoders it rises from chance at the first stored layer to its highest values in the last layers. What a representation knows about \emph{dog} is available for a breed it has never labeled.}

\label{app:cones}
\textbf{Strict cones.} The strict cone-nesting signature (\textsc{M3}, every child activation inside the parent cone) sits at its random baseline in all real models tested, while being satisfiable in synthetic cone data and cone-trained toy encoders, consistent with cones being a special case that real networks do not use, even where subspace nesting is strong.

\section{Building the Geometry into a Featurizer}
\label{app:tgsae}

If nested subspaces are the right picture, a featurizer that carries that prior should express the tree at little cost. Sparse autoencoders are the natural test bed, since hierarchy is already their known failure mode in the form of feature splitting \citep{bricken2023} and absorption \citep{chanin2024}. We compare sparse-autoencoder architectures at matched dictionary size and sparsity on toy, Qwen2.5-1.5B, DINOv2 and CLIP activations, three seeds each. The architectures are vanilla TopK \citep{gao2025}, an $L_1$ SAE, Matryoshka \citep{bussmann2025}, a tree-gated SAE that hard-wires subsumption, an additive subsumption penalty, a coarse-to-fine ``ladder'' of latent levels in which each level encodes the residual left by the coarser ones, and a supervised oracle whose code is forced to carry the true ancestor chain. Each dictionary is scored on tree recovery from its latents alone (the tree-reconstruction rule of Appendix~\ref{app:details}), on absorption (how often the parent's latents are silent on a child sample that the child's latents detect) and on reconstruction cost (Table~\ref{tab:sae}).

\textbf{Findings.} Nested scales recover the tree. The ladder reaches an ancestor-$F_1$ of $0.37$ to $0.40$ on all four datasets against $0.07$ to $0.34$ for vanilla TopK, at $0.60$ to $0.94$ of its error and at the level of the forced-support oracle ($0.31$ to $0.38$), which pays only $4$ to $9\%$ additional error for carrying the ancestor chain. Enforcing the subsumption order does not help recovery. Parent gates \citep{jenatton2010} and an additive parent-child penalty bind the latent order to the tree up to sixteen times above a shuffled null, while recovery stays where vanilla TopK leaves it. Absorption is not removed, since the ladder absorbs as often as vanilla TopK ($0.32$ to $0.57$ against $0.30$ to $0.56$, and the oracle $0.01$ to $0.16$). Ordinary dictionaries already inherit the geometry. On Qwen the parent's latent fires on the child's samples at $0.60$ to $0.64$, far above a matched null, and Gemma Scope's public dictionary \citep{lieberum2024} on layer 12 of Gemma-2-2B decodes the tree at an ancestor-$F_1$ of $0.33$, the linear-probe ceiling for that layer.

\begin{table}[t]
\centering
\scriptsize
\setlength{\tabcolsep}{2.0pt}
\begin{tabular}{l ccc ccc ccc ccc }
\toprule
 & \multicolumn{3}{c}{Toy} & \multicolumn{3}{c}{Qwen2.5-1.5B} & \multicolumn{3}{c}{DINOv2} & \multicolumn{3}{c}{CLIP} \\
\cmidrule(lr){2-4}\cmidrule(lr){5-7}\cmidrule(lr){8-10}\cmidrule(lr){11-13}
architecture & recov. & absorp. & cost & recov. & absorp. & cost & recov. & absorp. & cost & recov. & absorp. & cost \\
\midrule
vanilla TopK ($L_0$ 32) & 0.10$\pm$0.00 & 0.37 & 1.00 & 0.34$\pm$0.01 & 0.53 & 1.00 & 0.07$\pm$0.01 & 0.34 & 1.00 & 0.14$\pm$0.01 & 0.31 & 1.00 \\
vanilla TopK ($L_0$ 54) & 0.10$\pm$0.02 & 0.34 & 0.74 & 0.35$\pm$0.01 & 0.56 & 0.92 & 0.08$\pm$0.00 & 0.37 & 0.89 & 0.11$\pm$0.01 & 0.30 & 0.83 \\
$L_1$ SAE & 0.15$\pm$0.02 & 0.13 & 0.66 & 0.30$\pm$0.03 & 0.32 & 0.76 & n/a & n/a & n/a & n/a & n/a & n/a \\
Matryoshka & 0.24$\pm$0.09 & 0.16 & 0.96 & 0.40$\pm$0.04 & 0.51 & 1.08 & 0.21$\pm$0.06 & 0.45 & 1.14 & 0.39$\pm$0.01 & 0.25 & 1.19 \\
subsumption penalty & 0.13$\pm$0.01 & 0.30 & 1.05 & 0.28$\pm$0.09 & 0.60 & 1.01 & 0.08$\pm$0.01 & 0.34 & 1.04 & 0.12$\pm$0.01 & 0.31 & 1.04 \\
tree-gated & 0.33 & 0.25 & 3.17 & 0.29 & 0.29 & 3.11 & 0.28 & 0.25 & 3.38 & 0.30 & 0.18 & 3.33 \\
ladder ($L_0$ 32) & 0.24$\pm$0.00 & 0.39 & 0.93 & 0.36$\pm$0.04 & 0.54 & 1.02 & 0.18$\pm$0.07 & 0.37 & 1.06 & 0.35$\pm$0.02 & 0.35 & 1.05 \\
ladder ($L_0$ 54) & 0.39$\pm$0.01 & 0.42 & 0.60 & 0.37$\pm$0.00 & 0.57 & 0.94 & 0.37$\pm$0.01 & 0.42 & 0.94 & 0.40$\pm$0.02 & 0.32 & 0.86 \\
forced-support oracle & 0.37$\pm$0.01 & 0.01 & 1.05 & 0.38$\pm$0.02 & 0.16 & 1.04 & 0.34$\pm$0.00 & 0.14 & 1.06 & 0.31$\pm$0.02 & 0.15 & 1.09 \\
\midrule
exact-indicator features & 0.38 &  &  & 0.18 &  &  & 0.30 &  &  & 0.30 &  &  \\
linear-probe features & 0.42 &  &  & 0.36 &  &  & 0.38 &  &  & 0.36 &  &  \\
\bottomrule
\end{tabular}
\caption{\textbf{Sparse-autoencoder architectures at matched dictionary size.} For the toy transformer, Qwen2.5-1.5B, DINOv2 and CLIP activations, tree recovery from the latents alone (ancestor $F_1$, mean and standard deviation over three seeds where available), the absorption rate (the fraction of child samples detected by the child's latents on which the parent's latents are silent) and reconstruction cost (mean squared error relative to vanilla TopK at the same sparsity). The two reference rows give recovery from exact-indicator and from linear-probe features. Higher recovery, lower absorption and lower cost are better.}
\label{tab:sae}
\end{table}

\section{The Effect of Depth and Size}
\label{app:size}
\begin{figure}[h]
\centering
\includegraphics[width=0.98\linewidth]{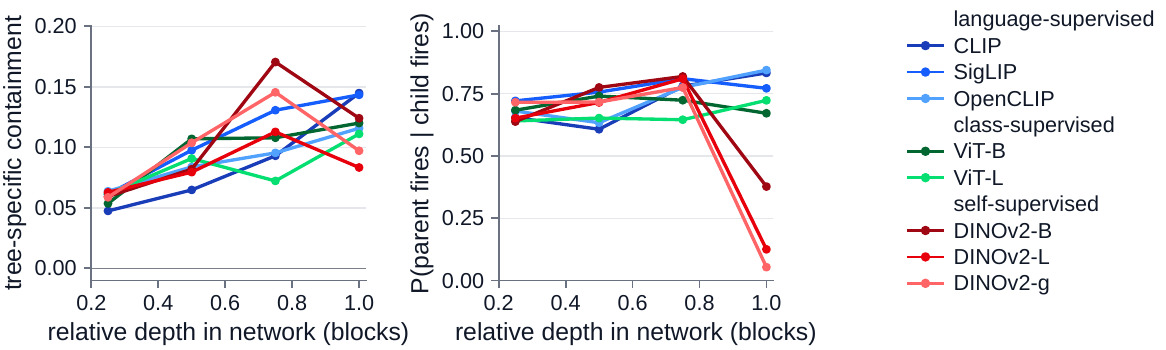}
\caption{\textbf{Both measurements across depth in the vision encoders.} One line per encoder, colored by training target (blues language-supervised, greens class-supervised, reds self-supervised). Depth counts transformer blocks from the first block to the output, and the earliest blocks are not drawn. The input embedding is left out, since its class token is the same vector for every image. (Left) Tree-specific containment, the held-out value minus its value under a shuffled pairing. (Right) Held-out subsumption, how often the parent's feature fires when the child's does.}
\vspace{-0.5cm}
\label{fig:depth}
\end{figure}

{\textbf{Both measurements across depth and size.} Figure~\ref{fig:depth} gives both measurements across depth in the vision encoders, the full version of the left panel of Figure~\ref{fig:depthsize}, and Table~\ref{tab:scaling} the fits against size at the output, at a matched relative depth and at each vision encoder's peak layer.}

Section~\ref{sec:large} reads the size ladders at the output layer. This appendix gives the same fits at a matched relative depth and at each encoder's peak layer, the paired comparison of the largest and the smallest model of every family, the tree rebuilt from activations at every size, and the sensitivity of the smallest widths to the dimension cap. Every model of a modality scores the same edges, so the paired differences are far tighter than the independent intervals. Where a family's medians approach zero, the fitted exponent is not meaningful and the paired difference is the reading.

\textbf{Matched depth and peak.} At relative depth 0.75 the decline of
tree-specific containment with size disappears in DINOv2 and in both CLIP
families and remains in the AugReg ladder, and at the peak layer no family
declines (Table~\ref{tab:scaling}). The
self-supervised readout, which falls by an order of magnitude with size at the output, is flat at relative depth 0.75.

\textbf{Paired differences.} The largest model of each vision ladder is a few hundredths less tree-specific than the smallest on the same edges, the language model ladders show no paired difference beyond two hundredths, and only the DINOv2 ladder shows a sizeable paired loss of the readout (Table~\ref{tab:scaling}).

\textbf{Recovery and the cap.} The tree rebuilt from activations under the containment rule is as good or better in the largest model of a ladder as in the smallest (ancestor-$F_1$ $0.70$, $0.78$, $0.83$ and $0.81$ from DINOv2 small to giant, and $0.70$ to $0.78$ across the OpenCLIP ladder). Repeating the analysis with the PCA cap lowered from 80 to 40 dimensions, which matters for the widths of 192 and 384, changes no exponent by more than 0.03.

\begin{table}[h]
\centering
\scriptsize
\setlength{\tabcolsep}{3pt}
\resizebox{\linewidth}{!}{%
\begin{tabular}{l c l l l l}
\toprule
 & & \multicolumn{2}{c}{tree-specific containment} & \multicolumn{2}{c}{held-out subsumption} \\
\cmidrule(lr){3-4}\cmidrule(lr){5-6}
family & sizes & exponent $b$ & largest minus smallest & exponent $b$ & largest minus smallest \\
\midrule
\multicolumn{6}{l}{\textit{output layer}} \\
\quad DINOv2 (self-supervised) & 4 & $-0.16$ [-0.22, -0.11] & $-0.037$ [-0.050, -0.023] & $-0.57$ [-0.93, -0.42] & $-0.210$ [-0.292, -0.163] \\
\quad AugReg ViT (class-supervised) & 4 & $-0.16$ [-0.20, -0.10] & $-0.041$ [-0.060, -0.022] & $+0.00$ [-0.03, +0.03] & $+0.000$ [-0.018, +0.014] \\
\quad ViT (class-supervised) & 2 & (2 sizes) & $-0.007$ [-0.013, -0.000] & (2 sizes) & $+0.000$ [+0.000, +0.007] \\
\quad OpenCLIP LAION-2B (language-supervised) & 5 & $-0.10$ [-0.12, -0.05] & $-0.026$ [-0.033, -0.017] & $-0.01$ [-0.03, -0.00] & $-0.010$ [-0.022, -0.002] \\
\quad OpenAI CLIP (language-supervised) & 3 & $-0.14$ [-0.23, -0.06] & $-0.024$ [-0.037, -0.017] & $-0.02$ [-0.04, +0.01] & $-0.004$ [-0.013, +0.000] \\
\quad Pythia (next token) & 7 & $+0.09$ [-0.04, +0.71] & $+0.016$ [-0.006, +0.033] & $+0.12$ [+0.04, +0.19] & $+0.051$ [+0.018, +0.089] \\
\quad Qwen2.5 (next token) & 4 & $-0.06$ [-0.34, +1.05] & $-0.010$ [-0.024, +0.004] & $+0.08$ [+0.04, +0.14] & $+0.025$ [+0.014, +0.042] \\
\quad GPT-2 (next token) & 3 & $+0.16$ [-0.06, +0.55] & $-0.007$ [-0.020, +0.012] & (2 sizes) & $+0.000$ [-0.002, +0.000] \\
\quad Gemma 3 (next token) & 3 & $-0.16$ [-0.24, -0.01] & $-0.015$ [-0.025, -0.006] & $+0.01$ [-0.10, +0.06] & $-0.001$ [-0.011, +0.000] \\
\midrule
\multicolumn{6}{l}{\textit{relative depth 0.75}} \\
\quad DINOv2 (self-supervised) & 4 & $-0.03$ [-0.08, +0.02] & $-0.006$ [-0.029, +0.007] & $-0.02$ [-0.03, -0.01] & $-0.025$ [-0.048, -0.007] \\
\quad AugReg ViT (class-supervised) & 4 & $-0.19$ [-0.24, -0.13] & $-0.070$ [-0.086, -0.041] & $-0.04$ [-0.06, -0.03] & $-0.074$ [-0.090, -0.056] \\
\quad ViT (class-supervised) & 2 & (2 sizes) & $-0.033$ [-0.044, -0.024] & (2 sizes) & $-0.040$ [-0.066, -0.021] \\
\quad OpenCLIP LAION-2B (language-supervised) & 5 & $-0.07$ [-0.14, +0.05] & $+0.006$ [-0.011, +0.016] & $+0.01$ [-0.03, +0.03] & $-0.004$ [-0.032, +0.008] \\
\quad OpenAI CLIP (language-supervised) & 3 & $+0.01$ [-0.12, +0.21] & $+0.021$ [+0.006, +0.035] & $-0.03$ [-0.05, +0.01] & $+0.001$ [-0.015, +0.008] \\
\quad Pythia (next token) & 7 & $+0.04$ [-0.10, +0.45] & $-0.018$ [-0.034, +0.021] & $+0.06$ [-0.04, +0.16] & $+0.000$ [-0.000, +0.001] \\
\quad Qwen2.5 (next token) & 3 & $+0.00$ [+0.00, +0.77] & $+0.000$ [-0.007, +0.007] & n/a & n/a \\
\quad GPT-2 (next token) & 4 & $+1.37$ [+0.12, +1.73] & $+0.001$ [-0.017, +0.026] & $+0.28$ [+0.00, +0.56] & $+0.000$ [+0.000, +0.004] \\
\quad Gemma 3 (next token) & 3 & $-0.10$ [-0.24, +0.06] & $-0.006$ [-0.026, +0.005] & $+0.10$ [+0.00, +0.18] & $+0.005$ [+0.000, +0.017] \\
\midrule
\multicolumn{6}{l}{\textit{peak layer (vision only)}} \\
\quad DINOv2 (self-supervised) & 4 & $-0.00$ [-0.09, +0.07] & $+0.000$ [-0.011, +0.013] & $+0.02$ [+0.01, +0.04] & $+0.040$ [+0.022, +0.057] \\
\quad AugReg ViT (class-supervised) & 4 & $+0.01$ [-0.09, +0.12] & $-0.001$ [-0.016, +0.022] & $-0.01$ [-0.01, +0.00] & $+0.001$ [-0.011, +0.014] \\
\quad ViT (class-supervised) & 2 & (2 sizes) & $-0.006$ [-0.020, +0.011] & (2 sizes) & $-0.029$ [-0.041, -0.015] \\
\quad OpenCLIP LAION-2B (language-supervised) & 5 & $+0.06$ [-0.13, +0.19] & $-0.013$ [-0.032, -0.000] & $-0.05$ [-0.09, -0.02] & $-0.048$ [-0.072, -0.012] \\
\quad OpenAI CLIP (language-supervised) & 3 & $+0.23$ [+0.01, +0.48] & $+0.007$ [-0.014, +0.028] & $-0.04$ [-0.08, -0.01] & $-0.008$ [-0.021, +0.009] \\
\bottomrule
\end{tabular}}
\caption{\textbf{The effect of size, family by family.} Fitted exponent $b$ of a power law in the parameter count, with its cluster-bootstrap interval, and the paired difference between the largest and the smallest model of the family on the same edges. Families with two sizes show the paired difference only. Models whose final layer is degenerate or whose rate-matched null saturates are left out of the subsumption fit. Where a family's medians approach zero the exponent is not meaningful and the paired difference is the reading.}
\label{tab:scaling}
\end{table}

\section{Curvature inside the Spans}
\label{app:manifold}
\textbf{Tests.} Every measurement in the main text is linear, so it shows
that hierarchy is carried by nested linear spans and cannot say whether the
clouds are also curved inside those spans. Four tests, validated on six synthetic geometries (nested flat subspaces, a nested torus, nested spherical caps, nested balls, span-only
nesting, and no hierarchy), address this on twenty-three networks spanning all model families, at every stored layer, with the same edges, held-out parents and
shuffled pairings. First, the intrinsic dimension of
each concept cloud (TwoNN, \citealp{facco2017}, and a maximum-likelihood estimator, \citealp{levina2004}, computed inside
the cloud's own span) is compared with that of a Gaussian cloud of the same
covariance, since a curved sheet has a lower intrinsic than linear dimension.
Second, region containment (the fraction of child samples inside a
nearest-neighbor support of the held-out parent, with its threshold set on the parent's
own samples) is compared with span containment through the paired probability
that the true parent scores above a shuffled parent. Third, chords between
far-apart samples of a cloud are scored by how far their interior points fall
from the data, relative to the same statistic on the Gaussian match, since
chords of a curved surface leave it while chords of a blob do not. Fourth,
local tangent spaces at child samples are tested for containment in the
parent's local tangent spaces at the same points.

\textbf{Curved clouds, linear hierarchy.} The clouds are curved, and the hierarchy is not. Inside its own span a concept cloud has an intrinsic dimension well below that of a Gaussian cloud with the same covariance, 0.60 of it in DINOv2, 0.71 in ViT, 0.65 in CLIP and 0.42 in Qwen2.5-1.5B at the output, with every interval excluding 1, which amounts to about nine to eleven intrinsic dimensions inside spans of about thirty in the vision encoders. Chords between far-apart samples leave the data more than chords of the Gaussian match do, by factors of 1.39, 1.41, 1.21 and 1.25 in the same four networks, and parent clouds behave the same way. The curvature grows with depth, from a dimension ratio of 0.89 and a chord factor of 1.10 in the second layer of DINOv2 to 0.60 and 1.39 at its output. None of this carries hierarchy beyond the spans. Region containment, which asks whether the child's samples fall inside the parent's own support, separates true parents from shuffled parents worse than span containment does in every network (a paired probability of 0.38 to 0.65 for the region against 0.85 to 0.94 for the span in the vision encoders, and 0.53 against 0.63 in Qwen2.5-1.5B), and its tree-specific excess is zero in DINOv2 and ViT (0.28 in CLIP, against a span excess of 0.14 that discriminates better). Local tangent nesting equals global span nesting to within 0.08 in every network. The tests detect curvature on a nested torus and on nested spherical caps, detect region nesting beyond spans on nested balls, and read flat on nested flat subspaces.

The full grid of networks says the same. Of the twenty networks with a usable final layer, eighteen have an intrinsic dimension below their Gaussian match with the interval excluding one, and seventeen fall below 0.7 of it, the language models lowest at 0.35 to 0.48. Chords leave the data more than in the Gaussian match in all twenty, and by more than 1.3 in the six class-supervised and self-supervised vision encoders (up to 2.0 in DINOv2 giant), against 1.17 to 1.21 in the language-supervised encoders and 1.13 to 1.29 in the language models. No network shows region containment separating parents better than span containment, and the gap is clearly negative in eighteen. Region containment is alive on its own only in the language-supervised encoders (excess 0.28 to 0.34) and weakly in two toys, where the span still discriminates better. Local tangents nest as the global spans do in every network. Across depth the curvature grows toward the output in the vision encoders and is flat in Llama-3.1-8B, while the region test ties with the span test in early and middle layers and loses to it at the output. The anisotropic layers in which every concept contains every other (the middle layers of Qwen2.5-7B and the final layer of GPT-2-medium) are excluded, since no containment statistic is interpretable there.

The nested subspace hypothesis is therefore the right level of description for the hierarchy. The clouds inside the spans are curved, so a probe or a featurizer that assumes Gaussian blobs will misjudge their shape, but a probe that reads the span reads the hierarchy.

\end{document}